\pdfoutput=1

\RequirePackage[T1]{fontenc}
\PassOptionsToPackage{nocompress}{cite}

\documentclass[10pt,cameraready]{ieeeconf}

\usepackage{bm}
\usepackage{siunitx}
\robustify\bfseries
\usepackage{booktabs}
\usepackage{tabularx}
\usepackage{pifont}
\newcommand{\cmark}{\ding{51}}
\newcommand{\xmark}{\ding{55}}
\usepackage{multirow}

\title{On-the-Fly S3D: Online Open-Vocabulary Semantic 3D Reconstruction from UAV Imagery}

\addauthor{Chunyu Dou}{1,2}
\addauthor{Yifei Yu}{1,2}
\addauthor{Tengfei Wang}{1}
\addauthor{Zongqian Zhan}{1}
\addauthor{Xin Wang}{1,3}

\addaffiliation{1}{School of Geodesy and Geomatics, Wuhan University, Wuhan, 430079, China}
\affiliationbreak
\addaffiliation{2}{$\ast$}{Equal contribution.}
\addaffiliation{3}{$\dagger$}{Corresponding author.}

\definecolor{linkblue}{RGB}{0, 82, 155}
\hypersetup{
  colorlinks=true,
  linkcolor=linkblue,
  citecolor=linkblue,
  urlcolor=linkblue
}

\begin{document}

\maketitle

\begin{abstract}
Online semantic 3D reconstruction from UAV imagery is vital for time-critical applications, yet existing methods struggle to balance geometric precision, 3D semantic accuracy, and computational efficiency for large-scale UAV images. In this paper, we present On-the-Fly S3D, an online, near real-time framework for open-vocabulary semantic 3D reconstruction from UAV RGB images. Our approach first employs online SfM constraints to align monocular depth predictions into a global unified scale, enabling incremental TSDF fusion for online dense reconstruction. Concurrently, each newly incoming image's 2D semantic score maps derived from an open-vocabulary segmentation model are projected onto the reconstructed 3D geometry. By enforcing depth consistency and local visibility constraints during multi-view semantic fusion, we effectively suppress noise from depth errors and occlusions. Evaluated on three large-scale STPLS3D scenes, our On-the-Fly S3D achieves significantly superior semantic accuracy and higher processing speeds compared to existing online baselines. Project page: \url{https://on-the-fly-s3d.pages.dev/}.
\end{abstract}

\section{Introduction}
\label{sec:introduction}

Online semantic 3D reconstruction from UAV (Unmanned Aerial Vehicle) imagery incrementally builds semantically labeled 3D environments during data acquisition, which is crucial for time-critical applications such as emergency response and field monitoring~\cite{semantic_realtime_uav}. However, maintaining geometric fidelity, semantic accuracy, and runtime efficiency across large aerial scenes remains highly challenging. Existing point cloud segmentation~\cite{point_transformer_v3} and multi-view semantic reconstruction methods~\cite{aerial_semantic_mvs} mostly rely on fixed class vocabularies. While OpenScene~\cite{openscene} and OutLangSplat~\cite{outlangsplat} enable flexible open-vocabulary scene understanding via vision-language models~\cite{clip}, they are inherently offline and cannot incrementally output semantic 3D maps during image capture. Conversely, conventional online mapping systems are limited to predefined classes~\cite{semantic_realtime_uav,semanticfusion}. Although recent online open-vocabulary methods (Open-Fusion~\cite{open_fusion}, OVO~\cite{ovo}, and EmbodiedSplat~\cite{embodiedsplat}) have emerged, they primarily rely on posed RGB-D observations or sequential indoor image streams. Extending these systems to large-scale UAV RGB imagery is severely hindered by limited inter-frame overlap, drastic viewpoint changes, and the absence of measured depth.

The rapid advancement of visual foundation models offers unprecedented possibilities for online semantic 3D reconstruction from RGB imagery alone. Monocular depth models (e.g., Depth Anything V2~\cite{depth_anything_v2}, Metric3D v2~\cite{metric3d_v2}) provide dense geometric predictions from individual images, while a remote sensing segmentation model like SegEarth-OV3~\cite{segearth_ov3}, built on SAM 3~\cite{sam3}, enables open-vocabulary 2D parsing without target-scene fine-tuning. However, naively integrating these models for online UAV semantic 3D reconstruction introduces two fundamental challenges. \textbf{First, cross-view scale ambiguity in monocular depth.} Relative depth predictions lack a common scale reference, and even metric-scale or prior-guided predictions may retain inconsistency across wide-baseline aerial views. Direct fusion of such misaligned depths inevitably produces duplicated or displaced 3D geometries. \textbf{Second, semantic drift induced by depth errors and severe occlusions.} Residual depth errors misalign 2D semantic projections with 3D geometries. Furthermore, in oblique aerial imagery, foreground objects frequently occlude background surfaces, causing foreground class predictions to be erroneously baked into the background geometry.

\begin{figure*}[t]
\centering
\includegraphics[width=\textwidth]{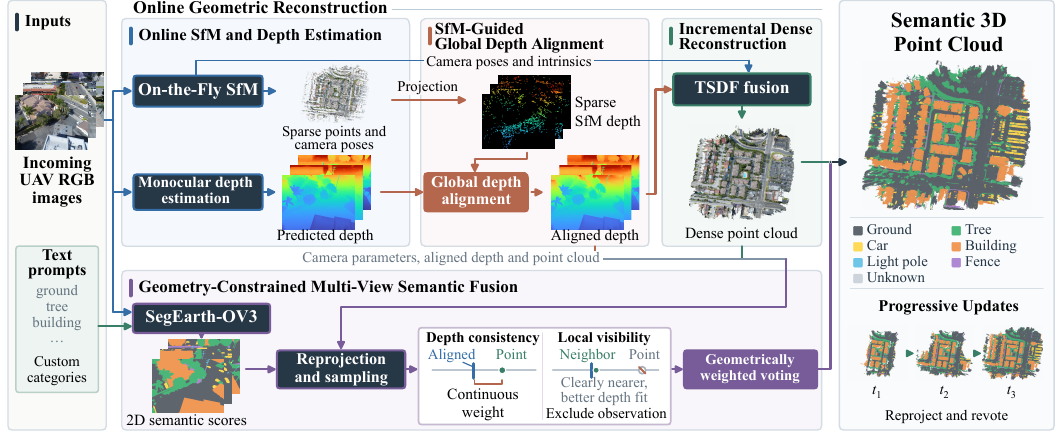}
\caption{Overview of On-the-Fly S3D. Online SfM provides camera parameters and sparse depth for global monocular depth alignment and incremental dense reconstruction through TSDF fusion. SegEarth-OV3~\cite{segearth_ov3} produces 2D semantic score maps for text-prompted classes. Depth consistency and local visibility determine the weights for semantic voting. Cross-view correspondences and accumulated class votes are updated as the point cloud changes.}
\label{fig:framework}
\end{figure*}

To bridge this gap, we present On-the-Fly S3D, an online framework for open-vocabulary semantic 3D reconstruction from UAV RGB imagery, synergizing online geometry recovery with text-driven semantic parsing. In the geometric branch, On-the-Fly SfM~\cite{sfm_on_the_fly} provides camera poses and sparse structure as a global geometric reference. We employ a global depth alignment strategy that maps per-frame predictions into a unified SfM scale, enabling incremental TSDF (Truncated Signed Distance Function) fusion~\cite{curless_levoy1996} for dense geometries. In the semantic branch, SegEarth-OV3~\cite{segearth_ov3} generates 2D semantic score maps for text queries. To tackle the aforementioned challenges, we introduce a geometry-constrained multi-view semantic fusion mechanism. By jointly evaluating depth consistency and local visibility, our method dynamically assigns observation weights, effectively suppressing erroneous label transfers caused by depth noise and occlusions. As new images arrive, the cross-view correspondences between 2D predictions and current 3D points, together with accumulated semantic votes, are updated to progressively yield a high-fidelity semantic 3D reconstruction. The main contributions are as follows:

\begin{itemize}
\item \textbf{A novel framework, On-the-Fly S3D, enabling open-vocabulary semantic 3D reconstruction for UAV RGB imagery.}
Our framework leverages online SfM as a geometric reference and supports different monocular depth models via global depth alignment. It combines incremental TSDF reconstruction with text-driven 2D semantic prediction to progressively generate semantic 3D point clouds without fine-tuning the models on the target scene.
\item \textbf{A geometry-constrained multi-view semantic fusion mechanism.}
By calibrating depth consistency thresholds from initial geometric observations and incorporating local visibility checks, our method dynamically weights cross-view semantic observations. This effectively mitigates semantic drift and occlusion-induced artifacts inherent in large-scale aerial mapping.
\end{itemize}

\section{Method}
\label{sec:method}

\subsection{Framework Overview}

As shown in Fig.~\ref{fig:framework}, our On-the-Fly S3D incrementally constructs an open-vocabulary semantic 3D point cloud from successive incoming UAV RGB images. Upon the arrival of a new image $I_i$, the On-the-Fly SfM module~\cite{sfm_on_the_fly} is invoked to estimate camera intrinsics $K_i$, a world-to-camera transformation $T_i$, and a sparse depth map $S_i$ obtained from the corresponding reprojected sparse 3D points. These outputs establish a globally consistent reference for subsequent geometric fusion and semantic projection.

Specifically, the proposed system operates two parallel branches: geometric reconstruction and semantic fusion. The geometric branch employs a pretrained monocular depth model to predict dense depth for each image. An SfM-guided global alignment strategy maps these predictions into a global unified scale. The aligned depths are then incrementally fused into a TSDF volume, from which the dense point cloud $\mathcal{P}_t$ is extracted. Concurrently, the semantic branch first leverages SegEarth-OV3~\cite{segearth_ov3} to generate 2D pixel-wise semantic score maps for a given set of text-specified class queries. To fuse the cross-view semantic cues, the aligned depth and current 3D geometry are explored to derive depth consistency weights and local visibility, which are then used to vote for the semantic label of each 3D point. Notably, the depth consistency thresholds are calibrated from geometric observations during initialization and remain fixed thereafter. As new images arrive and the point cloud updates accordingly, semantic labels are refined periodically so that geometry and semantics evolve synchronously and progressively.

\subsection{SfM-Guided Global Depth Alignment and Incremental Online Dense Reconstruction}

\noindent\textbf{SfM-guided global depth alignment.}
For an incoming image $I_i$, let $D_i^0$ denote the raw dense prediction from a specified monocular depth model, and $S_i$ denote the sparse depth map generated by online SfM. Depth correspondences $(D_i^0(\mathbf{u}),S_i(\mathbf{u}))$ are established at pixels with valid sparse depth. Five candidate function models are investigated to align the monocular depth predictions into a global unified scale, accounting for different relationships between predicted depths and SfM depths:
\begin{equation}
\begin{gathered}
\alpha d+\beta,\quad (\alpha d+\beta)^{-1},\quad
e^{\alpha\log d+\beta},\\[2pt]
\alpha d^2+\beta d+\gamma,\quad
(\alpha d^2+\beta d+\gamma)^{-1}.
\end{gathered}
\label{eq:mappings}
\end{equation}
RANSAC is leveraged to robustly obtain the parameters of each candidate model. Let $\mathcal{F}_i$ denote the set of valid candidates and $\mathcal{I}_i(f)$ represent the inlier set for candidate $f$. The best candidate function is selected by minimizing the root mean square error (RMSE) over the corresponding inlier sets in the SfM depth domain, which is applied to align the entire predicted monocular depth:
\begin{equation}
\begin{aligned}
f_i^\star &= \arg\min_{f\in\mathcal{F}_i}
\operatorname{RMSE}_{\mathcal{I}_i(f)}\!\left(f(D_i^0),S_i\right),\\
D_i(\mathbf{u}) &= f_i^\star\!\left(D_i^0(\mathbf{u})\right).
\end{aligned}
\label{eq:alignment}
\end{equation}

\noindent\textbf{Incremental online dense reconstruction.}
The aligned depths $D_i$, along with the intrinsics $K_i$ and poses $T_i$, are used to incrementally fuse multi-view observations into a common TSDF volume. For each voxel within the active update region, we project its 3D position onto the image plane to interpolate the aligned depth map. The signed distance is computed as the difference between the observed aligned depth and the voxel's depth in the camera coordinate system. After applying a truncation threshold, this signed distance is integrated into the TSDF volume via a weighted running average.

From this volume, our method extracts the current dense point cloud $\mathcal{P}_t$ for downstream semantic fusion and evaluation. The projected depths of $\mathcal{P}_t$ also construct a depth buffer, which is essential for local visibility checks in the semantic branch. Furthermore, during the initialization phase, a TSDF snapshot is preserved to provide reliable reconstructed depths for calibrating the depth consistency thresholds.

\subsection{Geometry-Constrained Multi-View Semantic Fusion}

\begin{figure}[t]
\centering
\includegraphics[width=\columnwidth]{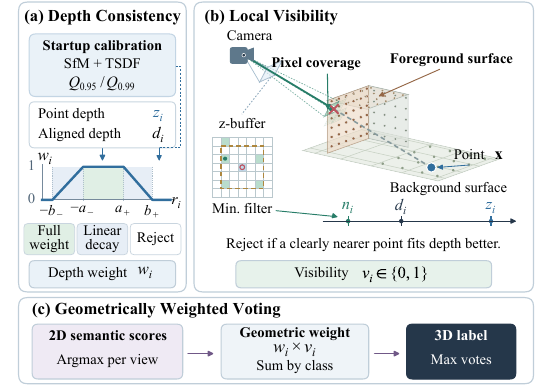}
\caption{Geometry-constrained multi-view semantic fusion. (a) Depth consistency weighting. (b) Local visibility checks using a depth buffer to detect occlusion. (c) Geometrically weighted semantic voting, where each view contributes a weight $w_i v_i$ to its predicted class.}
\label{fig:fusion}
\end{figure}

\noindent\textbf{2D open-vocabulary semantic parsing.}
Given image $I_i$ and a set of text queries $\mathcal{Q}=\{\mathcal{Q}_c\}_{c=1}^{C}$, the pretrained SegEarth-OV3~\cite{segearth_ov3} produces a 2D semantic score map $E_i=\mathcal{F}_{\mathrm{OV}}(I_i,\mathcal{Q})\in[0,1]^{C\times H_i\times W_i}$. Here, $\mathcal{Q}_c$ contains text prompts for class $c$, and $E_i(c,\mathbf{u})$ is its score at pixel $\mathbf{u}$. When multiple prompts are provided for the same class, their scores are merged via pixel-wise maximum. The resulting score map is bilinearly resampled onto the aligned depth grid and clipped to $[0,1]$. Notably, the class scores are retained in their original unnormalized form to preserve the relative confidence of each prediction, and the class with the maximum score determines the hard semantic assignment for that view.

\noindent\textbf{Depth consistency weighting.}
A 2D semantic prediction at a given pixel corresponds to the visible surface along that line of sight. However, multiple 3D points may project to the same pixel at different depths. Consequently, 3D points occluded by a nearer surface should not inherit the semantic label of that pixel. The aligned monocular depth estimates the depth of the visible surface, providing a geometric reference to verify this association.

For a 3D point $\mathbf{x}\in\mathcal{P}_t$, camera parameters $K_i,T_i$ determine its image projection $\mathbf{u}_i=\pi_i(\mathbf{x})$ and its camera depth $z_i$. At a valid projection, bilinear sampling of the aligned depth map yields $d_i=D_i(\mathbf{u}_i)$. Even for points lying on the true visible surface, discrepancies between $z_i$ and $d_i$ inevitably arise due to monocular prediction errors, residual alignment errors, and TSDF discretization. Depth consistency weighting therefore introduces a tolerance for these discrepancies.

For any pair of valid positive depths $(d_1,d_2)$, we define the signed relative depth residual:
\begin{equation}
\rho(d_1,d_2)
=
\frac{d_1-d_2}{\max(d_1,d_2)}
\in(-1,1).
\label{eq:residual}
\end{equation}
This residual is invariant to common positive scale transformation. Let $r_i=\rho(z_i,d_i)$. A positive residual means that the point's camera depth exceeds the aligned depth estimate (i.e., the point lies behind the expected surface), whereas a negative residual indicates the opposite. Separate thresholds are employed for the two directions, with zero residuals assigned to the positive branch. For branch $s\in\{+,-\}$, an acceptance threshold $a_s$ and a rejection threshold $b_s$ define the depth consistency weight:
\begin{equation}
w_i(\mathbf{x})=
\begin{cases}
1, & |r_i|\leq a_s,\\[3pt]
\dfrac{b_s-|r_i|}{b_s-a_s},
& a_s<|r_i|<b_s,\\[6pt]
0, & |r_i|\geq b_s.
\end{cases}
\label{eq:depth_weight}
\end{equation}
As illustrated in Fig.~\ref{fig:fusion}(a), observations within the acceptance range receive full weight, weights decrease linearly through the transition interval, and observations at or beyond the rejection threshold do not contribute to voting.

\noindent\textbf{Initialization-based threshold setup.}
Since the distribution of depth residuals in Eq.~\eqref{eq:residual} varies across different scenes and depth models, the thresholds are estimated from geometric observations during the initialization phase and remain fixed thereafter. After a preset number of valid images have been integrated, the system saves a TSDF snapshot along with the corresponding camera parameters, sparse SfM depths $S_i$, and aligned depths $D_i$. The threshold estimation utilizes this snapshot while the main reconstruction pipeline continues concurrently.

At pixels with valid sparse depth, we raycast the saved TSDF snapshot and output the corresponding camera depth $M_i(\mathbf{u})$. To select locations where these depths agree with the sparse SfM depths, we retain pixels only when $M_i(\mathbf{u})$, $S_i(\mathbf{u})$, and $D_i(\mathbf{u})$ are valid and positive as well as $\left|M_i(\mathbf{u})-S_i(\mathbf{u})\right|\leq\sqrt{3}\,h$, where $h$ is the TSDF voxel size and the voxel diagonal $\sqrt{3}\,h$ serves as the geometric tolerance. For selected pixels, we compute $\rho(M_i(\mathbf{u}),D_i(\mathbf{u}))$ to estimate the differences between the depths obtained from the TSDF snapshot and the aligned monocular depths. The absolute residuals are grouped into $\mathcal{R}_+$ and $\mathcal{R}_-$ by their original signs (with zero residuals assigned to $\mathcal{R}_+$), and the thresholds are determined by empirical quantiles:
\begin{equation}
a_s = Q_{0.95}(\mathcal{R}_s),\quad
b_s = Q_{0.99}(\mathcal{R}_s),\quad
s\in\{+,-\},
\label{eq:thresholds}
\end{equation}
where $Q_p$ denotes the empirical $p$-quantile. Valid threshold estimation requires sufficient samples in both branches and $0\leq a_s<b_s<1$. Crucially, this calibration process is entirely geometry-driven and requires no semantic annotations.

\noindent\textbf{Local visibility checks.}
An observation with a nonzero depth consistency weight may still be invalid if occluded by a foreground surface in the current view. In such cases, the foreground 2D class prediction would be erroneously associated with the background 3D point. Local gaps and projection errors in the point cloud can also cause occlusions to be missed if only the nearest depth at the projected pixel is checked. As shown in Fig.~\ref{fig:fusion}(b), we project all points in $\mathcal{P}_t$ within the image bounds into each view and store the minimum depth at each pixel to form a depth buffer. A neighborhood minimum filter gives the local minimum depth $n_i$ at $\mathbf{u}_i$.

Blindly rejecting observations where $z_i>n_i$ may erroneously discard valid observations on slanted walls or uneven terrain. Thus, for locations with valid neighborhood depth $n_i$, the visibility indicator is defined as
\begin{equation}
v_i(\mathbf{x})=
\begin{cases}
0, & z_i-n_i>\sqrt{3}\,h \;\land\; |\rho(n_i,d_i)|<|r_i|,\\[3pt]
1, & \text{otherwise}.
\end{cases}
\label{eq:visibility}
\end{equation}
If no valid neighborhood depth exists, $v_i(\mathbf{x})=1$. An observation is rejected only when the neighborhood minimum depth is sufficiently smaller than the current point's depth \textit{and} the foreground depth $n_i$ agrees better with the aligned depth $d_i$ than the current point's depth $z_i$ (i.e., $|\rho(n_i,d_i)|<|r_i|$). This dual condition ensures that the 2D semantic prediction genuinely belongs to a closer foreground surface, effectively preventing false occlusion rejections on complex geometries.

\noindent\textbf{Geometrically weighted voting.}
At a valid projection $\mathbf{u}_i$, the score map $E_i$ is bilinearly sampled to extract the predicted class $c_i^\star(\mathbf{x})=\arg\max_c E_i(c,\mathbf{u}_i)$. Let $\mathcal{O}_t(\mathbf{x})$ denote the observations available by time $t$ with valid projections, positive depths, and at least one positive sampled class score. As illustrated in Fig.~\ref{fig:fusion}(c), the accumulated vote weight for class $c$ is
\begin{equation}
A_{t,c}(\mathbf{x})=
\sum_{i\in\mathcal{O}_t(\mathbf{x})}
w_i(\mathbf{x})v_i(\mathbf{x})\,
\mathbf{1}\!\left[c=c_i^\star(\mathbf{x})\right],
\label{eq:voting}
\end{equation}
where $\mathbf{1}[\cdot]$ is the indicator function. The class with the highest accumulated weight is assigned to $\mathbf{x}$. Points with zero accumulated weight across all classes are labeled Unknown.

To maintain consistency as the geometry evolves, whenever new frames update the TSDF volume and the point cloud $\mathcal{P}_t$, the current 3D points are reprojected into previously processed views. The cached 2D score maps are resampled, and the geometric weights and class votes are re-evaluated. The calibrated depth consistency thresholds remain fixed throughout the entire online process.

\section{Experiments}
\label{sec:experiments}
\subsection{Experimental Setup}

\noindent\textbf{Dataset and comparison settings.}
We evaluate our method on three large-scale UAV scenes (RA, WMSC, and USC) from STPLS3D~\cite{stpls3d}, containing 1,970, 1,994, and 902 images, respectively. Investigated labels are mapped to six evaluation classes (Ground, Tree, Car, Light pole, Fence, and Building; mapping details in Appendix~\ref{app:data}). To ensure a fair comparison, all methods (our On-the-Fly S3D, Open-Fusion~\cite{open_fusion}, and OVO~\cite{ovo}) share identical images (without frame subsampling), camera poses, and aligned depths (derived from MoGe-2~\cite{moge2}), while retaining their native 2D semantic frontends (SegEarth-OV3~\cite{segearth_ov3} for ours) and map representations. Before evaluation, all reconstructions are aligned to the ground-truth (GT) coordinate system.

\noindent\textbf{Metrics and hardware.}
Semantic performance is evaluated using mIoU (with 5-NN voting) and a distance-constrained $\mathrm{mIoU}_{\tau}$, which penalizes predictions labeled Unknown or those lacking a valid match within distance $\tau$. We set $\tau=0.5$~m for RA and $\tau=1.0$~m for WMSC and USC, reflecting their respective reconstruction scales. Geometric quality is measured by Accuracy (Acc., mean nearest-neighbor distance to GT) and $\mathrm{F1}_{\tau}$. Experiments are conducted on a workstation with an Intel Core i9-14900KF CPU, 64 GB RAM, and one NVIDIA GeForce RTX 4090 GPU. System efficiency is reported as the average per-image processing time, encompassing online pose estimation, depth generation, and semantic mapping. Further implementation details, metric definitions, and timing procedures are provided in Appendices~\ref{app:data}, \ref{app:metrics}, and~\ref{app:timing}.

\begin{table}[t]
\centering
\caption{Overall comparison on STPLS3D. Semantic metrics and geometric $\mathrm{F1}_{\tau}$ are in \%; Acc. is in meters; Time is in s/image. \textbf{Bold} indicates the best result.}
\label{tab:comparison}

\setlength{\tabcolsep}{3pt}
\sisetup{
  mode=text,
  reset-text-series=false,
  text-series-to-math=true,
  table-number-alignment=center
}

\begin{tabular*}{\columnwidth}{
  @{\extracolsep{\fill}}
  ll
  S[table-format=2.2]
  S[table-format=2.2]
  S[table-format=1.3]
  S[table-format=2.2]
  S[table-format=1.2]
  @{}
}
\toprule
Scene & Method
& {mIoU $\uparrow$}
& {$\mathrm{mIoU}_{\tau}$ $\uparrow$}
& {Acc. $\downarrow$}
& {$\mathrm{F1}_{\tau}$ $\uparrow$}
& {Time$^{\dagger}$ $\downarrow$}\\
\midrule
\multirow{3}{*}{RA}
& Open-Fusion~\cite{open_fusion}
& 36.94 & 28.39 & 0.414 & 73.69 & 2.38\\
& OVO~\cite{ovo}
& 29.84 & 28.91 & 1.040 & 54.65 & 2.74\\
& Ours
& \bfseries 62.34 & \bfseries 45.05
& \bfseries 0.403 & \bfseries 73.76
& \bfseries 2.28\\
\midrule
\multirow{3}{*}{WMSC}
& Open-Fusion~\cite{open_fusion}
& \multicolumn{5}{c}{Did not complete}\\
& OVO~\cite{ovo}
& 25.04 & 24.63 & 1.902 & 55.65 & 3.19\\
& Ours
& \bfseries 48.61 & \bfseries 35.86
& \bfseries 1.502 & \bfseries 63.31
& \bfseries 2.99\\
\midrule
\multirow{3}{*}{USC}
& Open-Fusion~\cite{open_fusion}
& 32.36 & 24.74 & 0.985 & \bfseries 70.98 & 7.01\\
& OVO~\cite{ovo}
& 13.24 & 13.12 & 1.527 & 63.75 & 3.12\\
& Ours
& \bfseries 47.61 & \bfseries 35.55
& \bfseries 0.901 & 70.69 & \bfseries 2.34\\
\bottomrule
\end{tabular*}

\par\smallskip
\begin{minipage}{\columnwidth}
\footnotesize\raggedright
Open-Fusion fails to complete WMSC due to a computational bottleneck in its semantic association stage. $^{\dagger}$ Please refer to Appendix~\ref{app:timing} for timing breakdowns.
\end{minipage}
\end{table}

\subsection{Comparison with Existing Baselines}

\noindent\textbf{Quantitative results.}
Table~\ref{tab:comparison} demonstrates that On-the-Fly S3D substantially outperforms existing baselines in semantic accuracy across all three large-scale scenes. Compared to the best baseline in each scene, our method achieves remarkable absolute improvements of 25.40, 23.57, and 15.25 percentage points (pp) in mIoU on RA, WMSC, and USC, respectively. Under the distance-constrained metric $\mathrm{mIoU}_{\tau}$, the corresponding gains are 16.14, 11.23, and 10.81 pp. This confirms that our method converts multi-view semantic evidence into more accurate 3D semantic maps and retains its advantage when spatial correspondence is required.

Crucially, these semantic gains are achieved without compromising geometric fidelity. Our method has the lowest Acc. on all three scenes. While the geometric $\mathrm{F1}_{\tau}$ is comparable to Open-Fusion on RA and USC (and marginally lower by 0.29 pp on USC), it significantly surpasses OVO on WMSC. Notably, on RA, our method matches Open-Fusion's geometric quality while delivering a massive 25.40 pp mIoU advantage, demonstrating an optimal trade-off between geometry and semantics.

For runtime efficiency, the proposed framework exhibits superior scalability. Open-Fusion takes 7.01~s/image on USC, which has the largest reconstructed point cloud, and does not complete WMSC because semantic association stalls. The proposed method takes 2.28, 2.99, and 2.34~s/image on RA, WMSC, and USC, respectively, consistently outperforming all completed baseline runs.

\begin{figure}[!t]
\centering
\includegraphics[width=\columnwidth]{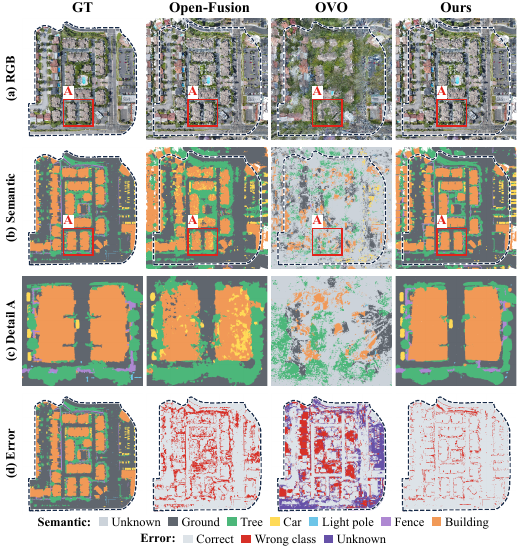}
\caption{Qualitative comparison on RA. From left to right: Ground Truth (GT), Open-Fusion, OVO, and Ours. From top to bottom: (a) RGB point clouds, (b) overall semantic maps, (c) zoomed-in view of detail A (red box), and (d) semantic error maps within the common evaluation region (dashed lines). In (d), labels are transferred via 5-NN without a distance cutoff.}
\label{fig:comparison}
\end{figure}

\noindent\textbf{Qualitative performance.}
As visualized in detail A of Fig.~\ref{fig:comparison}, baseline methods struggle with complex occlusions and boundary regions. Open-Fusion erroneously assigns the Car label to large roof areas and misses substantial parts of the surrounding fences, likely due to unhandled depth errors and occlusions. OVO suffers from severe label fragmentation, producing large Unknown regions and misclassifying parts of the buildings. Conversely, our method suppresses such erroneous associations. It accurately preserves sharp semantic boundaries around roofs, correctly isolates the car from adjacent vegetation, and provides highly consistent fence labeling, with notably fewer errors along building edges. The per-class results are reported in Appendix~\ref{app:per_class}, which also show the superiority of our On-the-Fly S3D.

\subsection{Ablation Studies}

\begin{table}[t]
\centering
\caption{Ablation studies. (a) Impact of geometric constraints on semantic fusion. (b) Depth models and global depth alignment on RA. Semantic metrics and geometric $\mathrm{F1}_{\tau}$ are in \%; Acc. is in meters.}
\label{tab:ablation}
\setlength{\tabcolsep}{4pt}
\sisetup{mode=text,reset-text-series=false,text-series-to-math=true,table-number-alignment=center}

\begin{minipage}{\columnwidth}
\centering
\textbf{(a) Geometric constraints for semantic fusion}\par\smallskip
\begin{tabular*}{\linewidth}{@{\extracolsep{\fill}}l*{4}{S[table-format=2.2]}@{}}
\toprule
 & \multicolumn{2}{c}{RA} & \multicolumn{2}{c}{USC}\\
\cmidrule(lr){2-3}\cmidrule(lr){4-5}
Fusion & {mIoU $\uparrow$} & {$\mathrm{mIoU}_{\tau}$ $\uparrow$} & {mIoU $\uparrow$} & {$\mathrm{mIoU}_{\tau}$ $\uparrow$}\\
\midrule
Hard voting & 49.73 & 36.51 & 34.21 & 24.33\\
Depth only & 61.98 & 44.94 & 46.57 & 34.88\\
Visibility only & 59.76 & 43.75 & 45.70 & 34.07\\
Full method & \bfseries 62.34 & \bfseries 45.05 & \bfseries 47.61 & \bfseries 35.55\\
\bottomrule
\end{tabular*}
\end{minipage}

\par\medskip
\begin{minipage}{\columnwidth}
\centering
\textbf{(b) Depth models and global alignment}\par\smallskip
\begin{tabular*}{\linewidth}{@{\extracolsep{\fill}}lcS[table-format=2.2]S[table-format=2.2]S[table-format=1.3]S[table-format=2.2]@{}}
\toprule
Model & Align. & {mIoU $\uparrow$} & {$\mathrm{mIoU}_{\tau}$ $\uparrow$} & {Acc. $\downarrow$} & {$\mathrm{F1}_{\tau}$ $\uparrow$}\\
\midrule
\multirow{2}{*}{\shortstack[l]{Depth Anything\\V2~\cite{depth_anything_v2}}} & \xmark & {---} & {---} & {---} & {---}\\
 & \cmark & 60.32 & 43.79 & 0.497 & 73.27\\
\multirow{2}{*}{MoGe-2~\cite{moge2}} & \xmark & 45.20 & 14.79 & 2.617 & 16.13\\
 & \cmark & \bfseries 62.34 & 45.05 & \bfseries 0.403 & 73.76\\
\multirow{2}{*}{\shortstack[l]{Prior Depth\\Anything~\cite{prior_depth_anything}}} & \xmark & 60.80 & 45.12 & 0.482 & 72.59\\
 & \cmark & 60.61 & \bfseries 45.64 & 0.499 & \bfseries 74.27\\
\bottomrule
\end{tabular*}
\end{minipage}

\par\smallskip
\begin{minipage}{\columnwidth}
\footnotesize\raggedright
In (a), Depth and Visibility denote depth consistency weighting and local visibility checks. Depth Anything V2 fails to produce a valid reconstruction without global alignment. \textbf{Bold} indicates the best value in each column.
\end{minipage}
\end{table}

\noindent\textbf{Geometry-constrained semantic fusion.}
Table~\ref{tab:ablation}(a) isolates the contributions of our depth consistency weighting and local visibility checks on RA and USC while keeping the 3D geometry, 2D score maps, and calibration parameters fixed. Compared with the naive hard voting, our full method improves mIoU by 12.61 pp and 13.40 pp on RA and USC, respectively, and $\mathrm{mIoU}_{\tau}$ by 8.54 pp and 11.22 pp. Depth consistency weighting alone accounts for most of this improvement by effectively downweighting depth-inconsistent observations. Incorporating local visibility checks also refines the results by preventing foreground occlusions from corrupting background semantics. Combining both constraints yields the optimal performance, confirming their complementary roles in handling depth noise and occlusions. For instance, on USC, adding local visibility to depth consistency further boosts mIoU and $\mathrm{mIoU}_{\tau}$ by 1.04 pp and 0.67 pp.

\begin{figure}[t]
\centering
\includegraphics[width=\columnwidth]{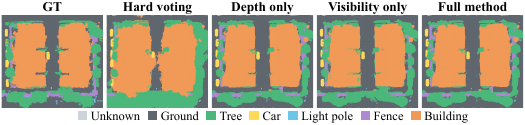}
\caption{Visual ablation of semantic fusion on detail A of RA in Fig.~\ref{fig:comparison}. All configurations share the same 3D point cloud and 2D score maps.}
\label{fig:ablation}
\end{figure}

Figure~\ref{fig:ablation} visually corroborates these quantitative gains. Hard voting spreads roof and tree labels onto nearby walls and ground. Fence points are largely mislabeled as ground or vegetation. Applying either depth consistency or local visibility yields clearer roof boundaries and more accurate fence and parked-car labels. The full method further reduces errors between buildings and around wall corners.

\noindent\textbf{Depth model compatibility and global alignment.}
Table~\ref{tab:ablation}(b) evaluates the framework's compatibility with three depth models on RA: relative-depth Depth Anything V2~\cite{depth_anything_v2}, metric MoGe-2~\cite{moge2}, and sparse-prior-guided Prior Depth Anything~\cite{prior_depth_anything}.

Without global alignment, MoGe-2 suffers from severe scale ambiguities across views, leading to catastrophic surface misalignment (Acc. degrades to 2.617~m) and poor semantic fusion. SfM-guided alignment rectifies this, dramatically improving both semantic and geometric metrics. For Prior Depth Anything with already strong sparse priors, global alignment slightly adjusts the hard label boundaries (causing a marginal 0.19 pp drop in mIoU), but significantly enhances spatial consistency ($\mathrm{mIoU}_{\tau}$) and geometric fidelity ($\mathrm{F1}_{\tau}$). After alignment, all viable depth models achieve mIoU above 60\%. These results underscore the necessity of SfM-guided alignment for robust multi-view fusion and highlight our framework's plug-and-play compatibility with various depth priors. Considering the balance of semantic accuracy and geometric error, MoGe-2 with global depth alignment is adopted for the remaining experiments.

\subsection{Progressive Reconstruction and Open-Vocabulary Capability}

\begin{table}[t]
\centering
\caption{Progressive reconstruction on RA. mIoU, coverage ($R_\tau$, geometric recall), and geometric $\mathrm{F1}_{\tau}$ are in \%.}
\label{tab:progressive}
\sisetup{mode=text,table-number-alignment=center}
\begin{tabular*}{\columnwidth}{@{\extracolsep{\fill}}lS[table-format=1.3]*{3}{S[table-format=2.2]}@{}}
\toprule
\shortstack[l]{Input progress\\(images)}
& {\shortstack{Points\\(million)}}
& {mIoU $\uparrow$}
& {\shortstack{Coverage\\$R_{\tau}$ $\uparrow$}}
& {$\mathrm{F1}_{\tau}$ $\uparrow$}\\
\midrule
25\% (493)   & 1.714 & 53.18 & 58.77 & 64.93\\
50\% (985)   & 2.334 & 61.42 & 69.79 & 72.06\\
75\% (1,478) & 2.569 & 61.92 & 69.49 & 72.63\\
100\% (1,970)& 2.726 & 62.26 & 70.43 & 73.95\\
\bottomrule
\end{tabular*}

\par\smallskip
\begin{minipage}{\columnwidth}
\footnotesize\raggedright
Snapshots are from an independent online run, with small differences from Table~\ref{tab:comparison} due to variation in online SfM and RANSAC.
\end{minipage}
\end{table}

\noindent\textbf{Progressive reconstruction.}
Table~\ref{tab:progressive} tracks the system's performance as the input sequence progresses, evaluating snapshots against the full ground truth. Point count, mIoU, and geometric $\mathrm{F1}_{\tau}$ consistently increase at successive stages, alongside overall coverage. Remarkably, after processing half of the sequence, mIoU reaches 61.42\%, merely 0.84 pp below the final result.

\noindent\textbf{Open-vocabulary capability.}
To demonstrate the zero-shot flexibility of our open-vocabulary design, we re-evaluate the fixed RA geometry by simply modifying the text queries. By splitting the original Ground class into Ground, Road, and Grass, and re-running the semantic fusion, the 8-class $\mathrm{mIoU}_{\tau}$ reaches 37.55\%. Crucially, the performance on the five unchanged classes remains stable, while the newly introduced Road and Grass achieve strong $\mathrm{IoU}_{\tau}$ scores of 51.69\% and 54.79\%, respectively. Furthermore, adding the text prompt ``swimming pool'' successfully assigns a distinct semantic label to the courtyard pool. These results confirm that our framework supports dynamic, retraining-free reconfiguration of semantic granularity purely through text prompts. More results are provided in Appendix~\ref{app:open_vocab}.

\section{Conclusion}
\label{sec:conclusion}

We present On-the-Fly S3D, a novel online framework for open-vocabulary semantic 3D reconstruction from UAV RGB imagery. By leveraging online SfM for global depth alignment and incremental TSDF fusion, our system achieves globally consistent dense reconstruction compatible with diverse monocular depth models. Crucially, a geometry-constrained semantic fusion mechanism, combining calibrated depth consistency weighting and local visibility checks, effectively mitigates depth noise and occlusion-induced semantic drift. Extensive experiments on large-scale STPLS3D scenes demonstrate that our method significantly outperforms baselines in semantic accuracy while achieving near real-time processing. Validated by robust ablations and progressive evaluations, our framework supports scalable, zero-shot flexible 3D scene understanding during data acquisition, offering a practical solution for time-critical applications like emergency response.

\bibliographystyle{IEEEtran}
\bibliography{refs}

\appendix
\setcounter{table}{0}
\renewcommand{\thetable}{S\arabic{table}}
\renewcommand{\theHtable}{S\arabic{table}}
\setcounter{figure}{0}
\renewcommand{\thefigure}{S\arabic{figure}}
\renewcommand{\theHfigure}{S\arabic{figure}}
\setcounter{equation}{0}
\renewcommand{\theequation}{S\arabic{equation}}
\renewcommand{\theHequation}{S\arabic{equation}}

\section{Data and Implementation Details}
\label{app:data}

Table~\ref{tab:scene_statistics} summarizes the input sequences and final point cloud sizes.

\begin{table}[!ht]
\centering
\caption{Scene and input statistics. Point counts are in millions.}
\label{tab:scene_statistics}
\sisetup{mode=text,table-number-alignment=center}
\begin{tabular*}{\columnwidth}{@{\extracolsep{\fill}}lcS[table-format=2.3]S[table-format=1.3]@{}}
\toprule
Scene & {Input images} & {Valid GT points} & {Reconstructed points} \\
\midrule
RA   & 1,970 &  6.825 & 2.705 \\
WMSC & 1,994 &  9.978 & 4.340 \\
USC  &   902 & 18.723 & 7.290 \\
\bottomrule
\end{tabular*}
\par\smallskip
\begin{minipage}{\columnwidth}
\scriptsize USC statistics refer to the selected subregion. Reconstructed point counts correspond to the comparison in Table~\ref{tab:comparison}.
\end{minipage}
\end{table}

\noindent\textbf{Implementation parameters.}
Both depth and projection grids have a resolution of $784\times588$, with camera intrinsics scaled accordingly. The TSDF voxel size $h$ is 0.02 SfM scene units for RA and WMSC and 0.03 for USC, with a truncation distance of $8h$ across all scenes. The acceptance threshold $a_s$ and rejection threshold $b_s$ for depth consistency weighting are calibrated using the first 30 integrated frames. Semantic fusion begins immediately after calibration finishes and is subsequently performed every five newly registered frames. For local visibility assessment, a fixed $5\times5$ minimum depth filter is applied to the depth buffer to obtain the local minimum depth $n_i$ for occlusion detection. Points with no valid votes are labeled Unknown. The semantic fusion ablations in Table~\ref{tab:ablation}(a) share exactly the same geometry, 2D semantic scores, and calibration parameters.

\noindent\textbf{Evaluation classes and text prompts.}
The main quantitative experiments use 13 English text prompts, grouped into six evaluation classes. Table~\ref{tab:prompts} gives the mapping used in this study from STPLS3D~\cite{stpls3d} label IDs to evaluation classes. All compared methods use the same vocabulary and evaluation mapping.

\begin{table}[!ht]
\centering
\caption{Evaluation class mapping and text prompts used in the six-class experiments.}
\label{tab:prompts}
\begin{tabularx}{\columnwidth}{@{}lp{0.26\columnwidth}X@{}}
\toprule
Class & Raw PLY IDs & Text prompts\\
\midrule
Ground & 15, 18, 19 & ground, road, grass, dirt, water\\
Tree & 2 & tree, vegetation\\
Car & 5 & car, truck\\
Light pole & 11 & light pole\\
Fence & 14 & fence\\
Building & 1, 13 & building, clutter\\
\bottomrule
\end{tabularx}
\par\smallskip
\begin{minipage}{\columnwidth}
\scriptsize Raw STPLS3D PLY class IDs present in the evaluated scenes, grouped under the six-class mapping (15: Road, 18: Dirt, 19: Grass; 1: Building, 13: Clutter).
\end{minipage}
\end{table}

\section{Evaluation Metrics}
\label{app:metrics}

Let $G$ denote the valid GT point set in the common evaluation region, $P$ the predicted point set, and $\ell(p)$ the label of predicted point $p\in P$.

\noindent\textbf{Semantic evaluation without a distance cutoff (mIoU).}
Following the five-nearest-neighbor evaluation in OVO~\cite{ovo}, this study transfers semantic labels at the class level. For each GT point $g\in G$, its five nearest predicted points $\mathcal{N}_5(g)$ vote with equal weights:
\begin{equation}
\hat{y}(g)=\arg\max_c\sum_{p\in\mathcal{N}_5(g)}
\mathbf{1}[\ell(p)=c].
\label{eq:knn}
\end{equation}
There is no distance cutoff. The candidate classes include the evaluation classes and Unknown, with predictions of Unknown counted as errors. For points with identical coordinates, only the one with the smallest original index is retained. Equal distance neighbors are ordered by original index, and voting ties are resolved using the smallest class ID.

\noindent\textbf{Distance-constrained semantic evaluation ($\mathrm{mIoU}_{\tau}$).}
For each GT point $g$, let $p^\star(g)=\arg\min_{p\in P}\|g-p\|_2$ be its nearest predicted point. The semantic label is transferred subject to a distance threshold $\tau$ as follows:
\begin{equation}
\hat{y}_{\tau}(g)=
\begin{cases}
\ell(p^\star(g)), & \|g-p^\star(g)\|_2\leq\tau,\\
\mathrm{Unmatched}, & \text{otherwise}.
\end{cases}
\label{eq:distance_transfer}
\end{equation}
Both Unknown and Unmatched are counted as false negatives for the corresponding GT class and excluded from the set of classes used for macro-averaging. For each label transfer strategy, the confusion matrix is computed over all valid GT points. Per-class intersection over union (IoU) and mean IoU (mIoU) are defined as:
\begin{equation}
\begin{aligned}
\mathrm{IoU}_c&=\frac{\mathrm{TP}_c}{\mathrm{TP}_c+\mathrm{FP}_c+\mathrm{FN}_c},\\
\mathrm{mIoU}&=\frac{1}{C}\sum_{c=1}^{C}\mathrm{IoU}_c,
\end{aligned}
\label{eq:miou}
\end{equation}
where $\mathrm{TP}_c$, $\mathrm{FP}_c$, and $\mathrm{FN}_c$ are the true positive, false positive, and false negative counts for class $c$. Under distance-constrained transfer, these metrics are denoted by $\mathrm{IoU}_{\tau,c}$ and $\mathrm{mIoU}_{\tau}$.

\begin{table*}[t]
\centering
\caption{Per-class $\mathrm{IoU}_{\tau}$ and overall $\mathrm{mIoU}_{\tau}$ (\%). \textbf{Bold} indicates the best value for each scene and column.}
\label{tab:per_class}
\sisetup{mode=text,reset-text-series=false,text-series-to-math=true,table-number-alignment=center}
\begin{tabular*}{\textwidth}{@{\extracolsep{\fill}}ll*{7}{S[table-format=2.2]}@{}}
\toprule
Scene & Method & {Ground} & {Tree} & {Car} & {Light pole} & {Fence} & {Building} & {$\mathrm{mIoU}_{\tau}$}\\
\midrule
\multirow{3}{*}{RA} & Open-Fusion & 60.92 & 31.27 & 24.20 & 0.00 & 0.54 & 53.44 & 28.39\\
                    & OVO & 39.30 & \bfseries 52.50 & 31.87 & 0.97 & 5.65 & 43.17 & 28.91\\
                    & Ours & \bfseries 75.91 & 38.16 & \bfseries 59.18 & \bfseries 9.54 & \bfseries 24.34 & \bfseries 63.17 & \bfseries 45.05\\
\midrule
\multirow{2}{*}{WMSC} & OVO & 48.03 & 46.94 & 8.41 & 0.00 & 0.44 & 43.98 & 24.63\\
                      & Ours & \bfseries 63.74 & \bfseries 49.81 & \bfseries 35.55 & \bfseries 1.81 & \bfseries 6.29 & \bfseries 57.93 & \bfseries 35.86\\
\midrule
\multirow{3}{*}{USC} & Open-Fusion & 36.94 & 37.46 & 23.52 & 0.00 & 0.00 & 50.52 & 24.74\\
                     & OVO & 20.52 & 23.16 & 1.20 & 0.00 & 0.00 & 33.86 & 13.12\\
                     & Ours & \bfseries 62.96 & \bfseries 41.16 & \bfseries 36.92 & \bfseries 8.82 & \bfseries 5.25 & \bfseries 58.22 & \bfseries 35.55\\
\bottomrule
\end{tabular*}
\end{table*}

\noindent\textbf{Geometric evaluation.}
The mean nearest-neighbor distance from the predicted point cloud to GT is
\begin{equation}
\mathrm{Acc.}=\frac{1}{|P|}\sum_{p\in P}\min_{g\in G}\|p-g\|_2.
\label{eq:accuracy}
\end{equation}
At threshold $\tau$, geometric precision, recall, and F1 are
\begin{equation}
\begin{aligned}
P_{\tau}&=\frac{1}{|P|}\sum_{p\in P}
\mathbf{1}\!\left[\min_{g\in G}\|p-g\|_2\leq\tau\right],\\
R_{\tau}&=\frac{1}{|G|}\sum_{g\in G}
\mathbf{1}\!\left[\min_{p\in P}\|g-p\|_2\leq\tau\right],\\
\mathrm{F1}_{\tau}&=\frac{2P_{\tau}R_{\tau}}{P_{\tau}+R_{\tau}}.
\end{aligned}
\label{eq:geometry}
\end{equation}
Geometric coverage in the main text is $R_{\tau}$. All methods use the same GT evaluation region and distance threshold within a scene.

\section{Per-Class Results and Distance Threshold Sensitivity}
\label{app:per_class}

Table~\ref{tab:per_class} shows that the proposed method performs best on five of the six RA classes and on all six classes in WMSC and USC. Improvements are particularly evident for small objects and thin structures, including Car, Fence, and Light pole. The only exception is Tree in RA, for which OVO achieves a higher $\mathrm{IoU}_{\tau}$.

\begin{table}[!ht]
\centering
\caption{Distance threshold sensitivity (\%). Distance-constrained columns use one nearest neighbor; the final column uses five-nearest-neighbor class voting without a cutoff. \textbf{Bold} indicates the best value for each scene and column.}
\label{tab:threshold_sensitivity}
\setlength{\tabcolsep}{4pt}
\sisetup{mode=text,reset-text-series=false,text-series-to-math=true,table-number-alignment=center}
\begin{tabular*}{\columnwidth}{@{\extracolsep{\fill}}ll*{4}{S[table-format=2.2]}@{}}
\toprule
 & & \multicolumn{3}{c}{$\mathrm{mIoU}_{\tau}$ (1-NN)} & {$\mathrm{mIoU}$ (5-NN)}\\
\cmidrule(lr){3-5}\cmidrule(lr){6-6}
Scene & Method & {0.3~m} & {0.5~m} & {1.0~m} & {No cutoff}\\
\midrule
\multirow{3}{*}{RA} & Open-Fusion & 21.24 & 28.39 & 33.67 & 36.94\\
                    & OVO & 28.75 & 28.91 & 28.97 & 29.84\\
                    & Ours & \bfseries 32.44 & \bfseries 45.05 & \bfseries 54.37 & \bfseries 62.34\\
\midrule
\multirow{2}{*}{WMSC} & OVO & \bfseries 23.94 & \bfseries 24.60 & 24.63 & 25.04\\
                      & Ours & 14.01 & 23.19 & \bfseries 35.86 & \bfseries 48.61\\
\midrule
\multirow{3}{*}{USC} & Open-Fusion & 9.99 & 16.29 & 24.74 & 32.36\\
                     & OVO & 12.16 & 13.00 & 13.12 & 13.24\\
                     & Ours & \bfseries 13.90 & \bfseries 22.66 & \bfseries 35.55 & \bfseries 47.61\\
\bottomrule
\end{tabular*}
\end{table}

Table~\ref{tab:threshold_sensitivity} shows that the proposed method outperforms the baselines under all reported semantic evaluation settings on RA and USC. On WMSC, it achieves lower scores than OVO at $\tau=0.3$~m and 0.5~m, but higher scores at $\tau=1.0$~m and without a distance cutoff. This discrepancy may be attributed to larger geometric errors in WMSC and differences in local point density between map representations. Under a strict 0.3--0.5~m cutoff, many GT points fall outside the matching radius and are thus classified as Unmatched. Increasing the threshold to 1.0~m improves matching coverage, allowing the stronger semantic classification to be reflected in the metric. These results suggest that distance-constrained semantic accuracy depends on both semantic prediction quality and spatial matching coverage.

\section{System Timing and Runtime Environment}
\label{app:timing}

The proposed method runs directly on the workstation described in Section~\ref{sec:experiments}. Open-Fusion~\cite{open_fusion} and OVO~\cite{ovo} run in WSL2 on the same workstation using their official Linux environments. Per-image system runtime includes geometric input generation from raw images and semantic map construction. For the baselines, it is computed as:
\begin{equation}
t_{\mathrm{sys}}=t_{\mathrm{input}}+t_{\mathrm{mapping}},
\label{eq:timing}
\end{equation}
where $t_{\mathrm{input}}$ is the average time per image required to estimate camera poses via online SfM and generate globally aligned depth maps under the same input configuration, and $t_{\mathrm{mapping}}$ is the average semantic mapping time per image for each baseline. For the proposed method, the per-image runtime is measured directly from end-to-end online processing under the same configuration used for accuracy evaluation. Table~\ref{tab:runtime} reports the system runtime breakdown.

\begin{table}[!ht]
\centering
\caption{Per-image runtime breakdown (in s/image).}
\label{tab:runtime}
\sisetup{mode=text,reset-text-series=false,text-series-to-math=true,table-number-alignment=center}
\begin{tabular*}{\columnwidth}{@{\extracolsep{\fill}}ll*{3}{S[table-format=1.2]}@{}}
\toprule
Scene & Method & {Input} & {Mapping} & {Total} \\
\midrule
\multirow{3}{*}{RA}   & Open-Fusion & 1.38 & 1.00 & 2.38 \\
                      & OVO         & 1.38 & 1.36 & 2.74 \\
                      & Ours        & {---} & {---} & 2.28 \\
\midrule
\multirow{2}{*}{WMSC} & OVO         & 1.92 & 1.27 & 3.19 \\
                      & Ours        & {---} & {---} & 2.99 \\
\midrule
\multirow{3}{*}{USC}  & Open-Fusion & 1.40 & 5.61 & 7.01 \\
                      & OVO         & 1.40 & 1.72 & 3.12 \\
                      & Ours        & {---} & {---} & 2.34 \\
\bottomrule
\end{tabular*}
\par\smallskip
\begin{minipage}{\columnwidth}
\scriptsize Input, Mapping, and Total denote average processing times per image $t_{\mathrm{input}}$, $t_{\mathrm{mapping}}$, and $t_{\mathrm{sys}}$, respectively. Only the end-to-end pipeline time is reported for the proposed method. Open-Fusion on WMSC is omitted because its semantic association stage stalled and the run did not complete.
\end{minipage}
\end{table}

\begin{figure*}[!t]
\centering
\includegraphics[width=\textwidth]{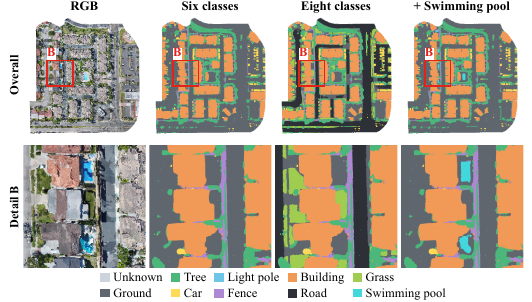}
\caption{Text-based vocabulary expansion on RA. The top row shows the overall scene, and the bottom row shows detail B. Columns show the RGB point cloud, six-class labels, eight-class labels with Road and Grass separated, and the six-class vocabulary extended with ``swimming pool.'' All configurations use the same geometry. The 2D semantic scores are recomputed and fused separately for each vocabulary.}
\label{fig:vocabulary}
\end{figure*}

The proposed system achieves average runtimes of 2.28, 2.99, and 2.34~s/image on RA, WMSC, and USC, respectively. On USC, the scene with the largest reconstructed point cloud, Open-Fusion requires 5.61~s/image for semantic mapping alone, whereas the proposed pipeline completes end-to-end processing in just 2.34~s/image. These results highlight the computational efficiency and scalability of the proposed method for large-scale aerial reconstruction.

\section{Open-Vocabulary Experiments}
\label{app:open_vocab}

For the eight-class experiment on RA, the original Ground class is split into Road (ID~15, ``road''), Grass (ID~19, ``grass''), and residual Ground (ID~18, ``ground, dirt, water''), with the other five classes unchanged. Geometry and camera parameters from the main experiment are reused. Only the 2D semantic score maps and their geometry-constrained fusion are recomputed for the new vocabulary. Table~\ref{tab:vocabulary} lists the results.

\begin{table}[!ht]
\centering
\caption{Open-vocabulary class expansion on RA ($\mathrm{IoU}_{\tau}$ / $\mathrm{mIoU}_{\tau}$, \%).}
\label{tab:vocabulary}
\sisetup{mode=text,reset-text-series=false,text-series-to-math=true,table-number-alignment=center}
\begin{tabular*}{\columnwidth}{@{\extracolsep{\fill}}l*{2}{S[table-format=2.2]}@{}}
\toprule
Class & {6-class} & {8-class} \\
\midrule
Ground     & 75.91 & 1.01  \\
Road       & {---} & 51.69 \\
Grass      & {---} & 54.79 \\
\midrule
Tree       & 38.16 & 37.82 \\
Car        & 59.18 & 57.92 \\
Light pole & 9.54  & 9.65  \\
Fence      & 24.34 & 24.35 \\
Building   & 63.17 & 63.19 \\
\midrule
Overall $\mathrm{mIoU}_{\tau}$ & 45.05 & 37.55 \\
\bottomrule
\end{tabular*}
\end{table}

Road and Grass achieve $\mathrm{IoU}_{\tau}$ scores of 51.69\% and 54.79\%, respectively. The other five classes retain performance comparable to that of the six-class setting. The remaining Ground class achieves an $\mathrm{IoU}_{\tau}$ of only 1.01\%, which may be due to its limited spatial coverage and ambiguous semantic boundaries around road edges and bare soil.

To further demonstrate vocabulary flexibility, the text prompt ``swimming pool,'' absent from the main vocabulary, is added to the original vocabulary. As shown in Fig.~\ref{fig:vocabulary}, the courtyard swimming pool is assigned a distinct 3D semantic label, distinguishing it from the broader category to which it was previously assigned.

\end{document}